\documentclass[10pt,twocolumn,letterpaper]{article}

\usepackage[pagenumbers]{cvpr} 

\usepackage{tcolorbox}

\usepackage{multicol}

\definecolor{cvprblue}{rgb}{0.21,0.49,0.74}
\usepackage[pagebackref,breaklinks,colorlinks,allcolors=cvprblue]{hyperref}

\def\confName{CVPR}
\def\confYear{2027}

\title{DesignX: Coding and Generation for Recommendation-Based Visual Design}

\newcommand{\aff}[1]{\textsuperscript{\normalfont #1}}
\author{Bin Xia\aff{1}, Jian Wang\aff{2}, Jiehui Huang\aff{2}, Wenhu Zhang\aff{2}, Chengyao Wang\aff{1},\\ Sitong Wu\aff{1}, Mingkang Zhu\aff{1}, Meng Chu\aff{2}, Zhao Wang\aff{3}, Yitong Wang\aff{3},\\ Changsheng Lu\aff{2}, Wenbo Li\aff{1}, Bei Yu\aff{1}, and Jiaya Jia\aff{2} \\
\textsuperscript{1}CUHK\;
\textsuperscript{2}HKUST\;
\textsuperscript{3}ByteDance Inc\; \\
\includegraphics[height=1.0em]{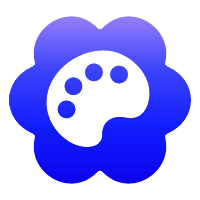}\hspace{0.5em}{\small \textbf{\url{https://zj-binxia.github.io/designx-project-page/}}}
}

\begin{document}
\renewcommand{\figurename}{Fig.}

\twocolumn[{
\maketitle
\begin{center}
    \vspace{-5mm}
    \captionsetup{type=figure}
    \includegraphics[width=1\linewidth]{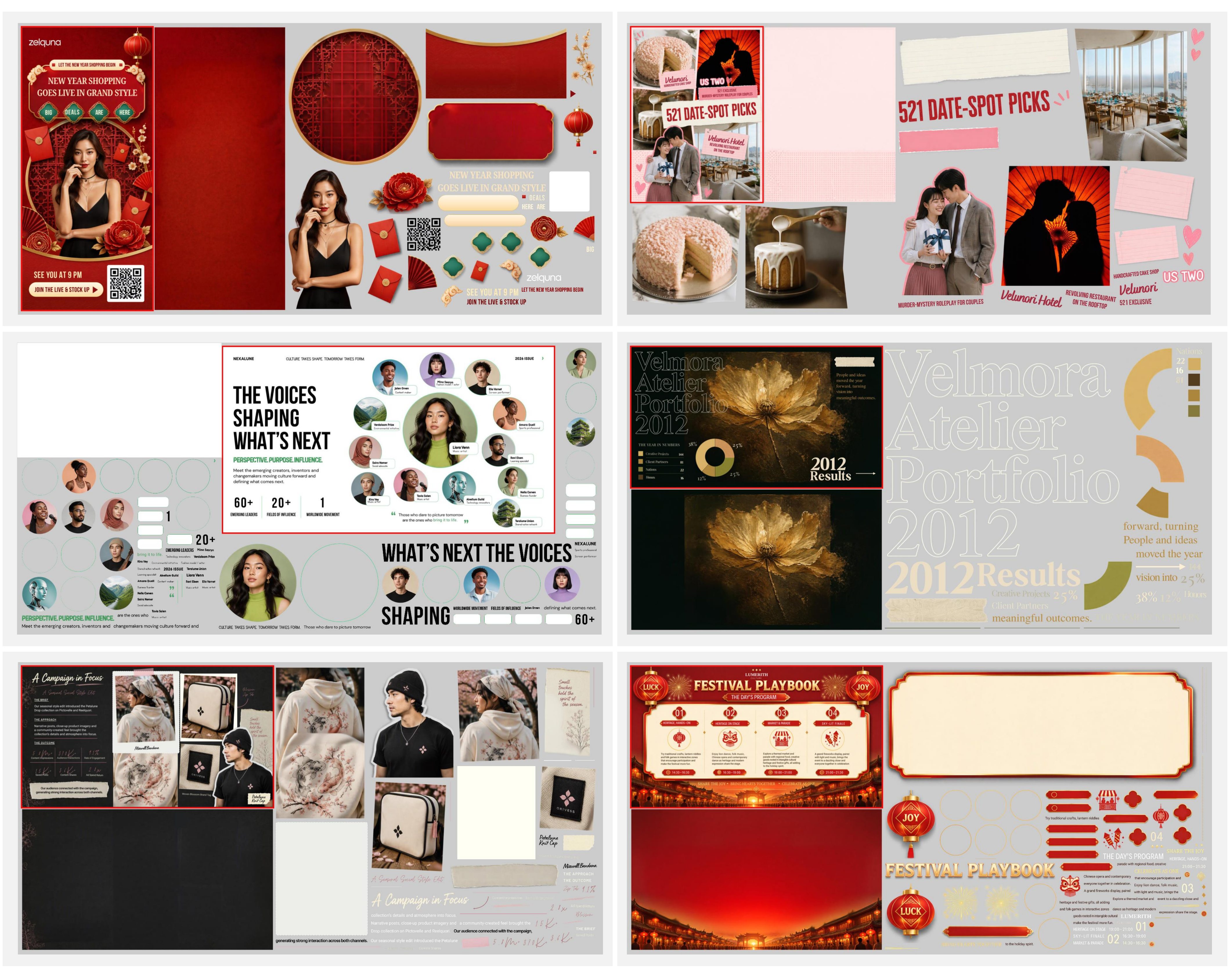}
    \vspace{-7mm}
    \captionof{figure}{\textbf{Gallery of DesignX.} Designs generated by our recommendation-based visual design agent can be decomposed into raster layers, editable text, and vector graphics, supporting over a hundred layers. Examples in red boxes are decomposed into editable elements, where text and vector shapes can be directly modified in PowerPoint, including properties such as text attributes and color fills.
     }
    \label{fig:summary}
\end{center}
}]

\begin{abstract}
Despite recent advances in AI visual generation, professional design still faces two challenges: enabling non-experts to create professional-quality designs and converting raster images into unified, editable representations of raster images, vector graphics, and text. To address these challenges, we present \textbf{DesignX}, a recommendation-based visual design agent that enables both professional design creation and raster image decomposition. For the visual design agent, we construct a large-scale template library covering diverse visual design categories and develop three specialized skills: a cataloging skill for organizing and continuously expanding the template library, a coarse-to-fine retrieval skill for efficiently identifying relevant templates, and a generation skill that adapts templates according to user requirements. We also introduce a preference memory that makes recommendations more personalized with each interaction. Beyond raster-only generation, we introduce a raster image decomposition framework consisting of a vision-language model (VLM), an RGBA-based diffusion transformer (DiT), and a text-attribute predictor. Specifically, we design a structured decomposition protocol that enables the VLM to parse visual design into six editable elements with positions and descriptions while directly generating code for simple vector primitives. The RGBA-based DiT extracts individual layers from VLM descriptions and completes occluded regions, while the text-attribute predictor jointly predicts typography attributes through a multi-head Transformer architecture. Furthermore, we introduce synthetic collage data augmentation to improve model robustness. Finally, we establish a comprehensive visual design benchmark spanning diverse categories to facilitate future research. Extensive experiments demonstrate that DesignX improves visual design quality, and our decomposition framework surpasses existing SOTA commercial solutions. We have released the code and template library.
\end{abstract}    
\vspace{-2mm}
\section{Introduction}
\label{sec:intro}

Visual design is an increasingly important application of generative AI~\citep{LDM,dalle2,Imagen,sd3}, spanning diverse scenarios such as posters, presentation slides, infographics, academic figures, social media graphics, and user interfaces, among others. Visual design is primarily driven by two paradigms: coding-based approaches, exemplified by coding agents such as Claude Design, and generation-based approaches, represented by visual generation models such as GPT-Image-2. With the rapid advancement of large language models (LLMs) and visual generation models, both paradigms have achieved remarkable progress and gained widespread recognition in practical design applications.

Coding agents can create and edit presentation slides or HTML-based interfaces from instructions, while recent visual generation models have made remarkable progress in instruction following, visual composition, and text rendering, often producing more visually compelling designs. This suggests a promising future workflow: users first create high-quality designs with generative models, then convert the resulting raster images into editable representations for existing design platforms such as PowerPoint, where they can be further refined manually or with coding agents.

Visual design is subjective, and non-experts with limited exposure to design examples often struggle to articulate their preferences. They typically specify only functional requirements, leaving design decisions to generative models and often getting generic results.
A visual design agent can help address this challenge by understanding the user’s intent and recommending several high-quality design references in different styles. By previewing these professional templates, users can more easily discover their preferences and adapt a design of their choice without searching for references themselves.
Directly searching the Internet for templates, however, is inefficient and unreliable: low-quality examples greatly outnumber high-quality ones, many design platforms restrict automated access, and current models still have limited ability to reliably assess visual quality. Consequently, web-based search can consume substantial time and tokens while still producing unsatisfactory results.

To this end, we build and maintain a high-quality template library covering diverse design categories and application scenarios, where each template can be viewed as a reusable visual design skill. Given the scale of the library, it is impractical to load all skill summaries into the model context for automatic selection, as in Codex. We therefore develop three complementary skills on top of the library (Fig.~\ref{fig:method}): \textbf{(1) Cataloging}, which assigns multi-dimensional metadata to each template for efficient retrieval by both users and the visual design agent; \textbf{(2) Retrieval}, which understands the user’s requirements and employs a coarse-to-fine search strategy over the design library to narrow the search space and identify a small set of relevant candidates for user selection; and \textbf{(3) Generation}, which combines the selected template with the user’s requirements to produce a satisfactory design. We also introduce a preference memory scheme that stores each user request and the template the user selects. From the second interaction onward, the agent can infer the user’s design preferences across use cases. The retrieval skill selects 40\% of candidate templates using both the current request and these preferences, and 60\% using the request alone to help users discover new design options.




However, our visual design agent currently produces only raster images, limiting its use in professional workflows that often combine raster and vector elements, such as PowerPoint. Editable visual designs can also work with coding agents to automate design modification and enable applications like web design. Existing studies~\citep{qwen-image-layer,omnipsd} mainly focus on decomposing a raster image into multiple raster layers, while other essential aspects of editability, such as reconstructing editable text and simple vector graphics, remain largely unexplored.

To this end, in DesignX, we further study a framework for converting raster images into editable visual designs composed of raster layers, editable text, and simple vector graphics. Our framework integrates a VLM, an RGBA-based DiT, and a text-attribute predictor.
Specifically, \textbf{(1)} we design a structured decomposition protocol that enables the VLM to parse a visual design into six editable element categories and predict their spatial locations, layer order, and content. For simple vector elements, such as lines and geometric shapes commonly used in PowerPoint, the VLM directly generates executable code for reconstruction.
\textbf{(2)} To improve typography recovery, we introduce a Transformer-based multi-head text-attribute predictor that jointly models correlated font attribute, such as font family, font size, and other typographic properties. We find that it predicts text attributes more accurately and efficiently than directly using a VLM.
\textbf{(3)} For the RGBA-based DiT, we train a description-guided extraction mechanism that recovers target layers from local image crops, completes occluded regions, and removes irrelevant objects from the results.
\textbf{(4)} For training, we develop a hybrid training scheme that combines synthetic collage data with real-world design data, improving robustness and generalization across diverse visual designs.
Additionally, existing studies largely overlook the joint reconstruction of raster elements, editable text, and vector graphics. To address this gap, we introduce a benchmark covering diverse design categories with both generated and real-world data, along with a comprehensive evaluation protocol. Our contributions are:
\begin{itemize}
\item We build a large-scale, high-quality template library spanning diverse design categories and scenarios, and develop a visual design agent with preference-aware automatic template recommendation to create high-quality designs.

\item We propose a structured protocol for jointly decomposing raster images, editable text, and vector graphics, and develop a unified framework integrating a VLM, an RGBA-based DiT, and a text-attribute predictor. We further introduce synthetic collage data to enhance robustness.

\item We introduce a DesignX benchmark, covering diverse design categories, with a comprehensive evaluation protocol for jointly decomposing designs into raster images, editable text, and vector graphics.

\item DesignX bridges AI generation and editable design, enabling end-to-end creation and decomposition while outperforming leading commercial systems.
\end{itemize}
\vspace{-2mm}
\section{Related Work}
\vspace{-1mm}
\textbf{Agentic Visual Design.} Early visual design agents, such as LLMGA~\citep{llmga}, explored how agents could improve general visual design and user interaction. After that, PPTAgent~\citep{pptagent} extracts page functions and content patterns from reference presentations to generate new slides, while AutoFigure~\citep{autofigure} and PaperBanana~\citep{paperbanana} generate scientific illustrations through planning, rendering, and iterative refinement. Besides, some work~\citep{creo,designscape,sequentialgallery,aesthetiq,designpref} has explored how design preferences can inform visual design systems. Recent works~\citep{Mind-brush,Gen-searcher} further improve generation through multimodal retrieval, optimized search strategies, and memory-augmented reasoning. 
 Additionally, existing approaches~\citep{Qwen-Image-Agent} often retrieve design knowledge or references from the open web, where noisy information and poor template quality make it difficult to reliably recommend high-quality designs. To address this issue, our DesignX builds a large-scale, high-quality visual design template library spanning diverse categories and scenarios, providing a curated knowledge base for template retrieval and recommendation. We further introduce three specialized skills—cataloging, retrieval, and generation—to continuously expand the library, efficiently identify templates that match user requirements, and generate professional designs guided by selected templates. We also introduce a preference memory that learns users’ design preferences to improve template recommendations. 



\textbf{Raster Image Decomposition.} 
Early AI-based graphic design method~\citep{cole,layerdiffuse} generate multi-layer compositions from scratch. For example, ART~\citep{art} jointly predicts composite images and transparent foreground layers from global text and regional layouts. Compared with generating multi-layer compositions from scratch, generating a complete design directly with a visual generation model can yield greater compositional coherence and more refined layouts and designs. Making the resulting raster design editable requires decomposing it into individual elements. 
Some works~\cite{starvector,omnisvg,internsvg} can convert simple raster graphics, such as icons, into SVG paths. However, these methods cannot handle complex designs such as infographics and webpages or decompose them into semantic layers with independently editable objects. Existing approaches~\citep{layerd,omnipsd, accordion} generally follow either iterative top-layer extraction with background inpainting, or joint prediction of multiple RGBA raster image layers within a diffusion model~\citep{qwen-image-layer,mrt, lade,rowles2026stable}. Moreover, recent works~\citep{autofigure-edit,redesign} employ agent-based pipelines to improve decomposition quality, while others~\citep{mulan,prismlayers} enhance decomposition performance by constructing high-quality synthetic training data. Compared with previous methods such as Accordion~\cite{accordion}, DesignX provides a commercial-grade solution: \textbf{(1)} We propose a scheme for generating synthetic training data to supplement human-authored PSDs, narrow the distribution gap, and improve robustness on AI-generated designs. 
\textbf{(2)} Accordion’s VLM predictions lack the accuracy and detail needed for faithful text reconstruction. DesignX uses a dedicated predictor for typographic attributes such as font size, letter spacing, and line spacing.
\textbf{(3)} Prior work provides limited support for editing simple shapes and lines in design software. DesignX generates them as code, enabling native editing.
\textbf{(4)} Accordion omits object descriptions, leaving SAM to decide what to segment without a global VLM description. This can lead to decomposition errors. Moreover, repeated top-down inpainting can also compound artifacts. In DesignX, a global layer plan generated by the VLM guides RGBA-based DiT to extract layers in parallel.
\textbf{(5)} DesignX’s six-category decomposition protocol is more comprehensive and practical than Accordion’s three-category protocol.

\vspace{-2mm}
\section{Methodology}
\vspace{-1mm}
\begin{figure*}[t]
\centering
    \includegraphics[width=1\linewidth]{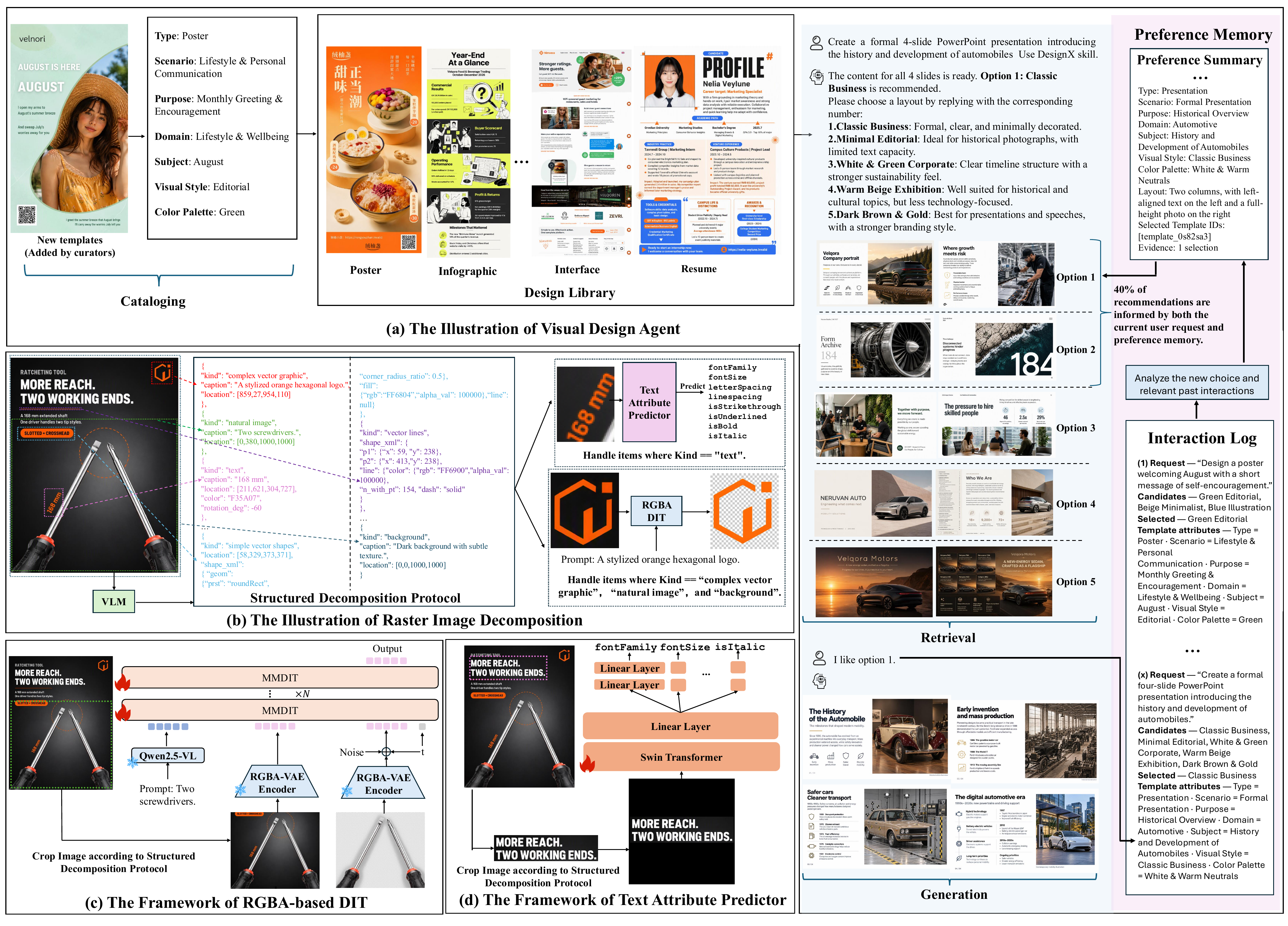}
    \vspace{-8mm}
\captionof{figure}{Overview of DesignX.
\textbf{(a)} Our recommendation-based visual design agent is built on a large-scale design library covering diverse categories and scenarios. Three skills support its use: \emph{Cataloging} assigns semantic tags, \emph{Retrieval} performs coarse-to-fine template search, and \emph{Generation} combines the selected template with user instructions to produce the final design. We also introduce Preference Memory to personalize recommendations based on past template selections.
\textbf{(b)} Our decomposition framework parses a design into six element categories. Simple vector shapes and lines are reconstructed from VLM-generated code, while complex vector graphics, natural images, and backgrounds are extracted by an RGBA-based DiT guided by VLM-generated descriptions. Text is reconstructed using a text-attribute predictor.
\textbf{(c)} The RGBA-based DiT operates on cropped target regions to reduce computation.
\textbf{(d)} The text-attribute predictor uses a shared backbone with multiple heads to jointly predict correlated typography attributes.}
    \label{fig:method}
\vspace{-4mm}
\end{figure*}
\subsection{Recommendation-Based Visual Design Agent}
\label{sec:design_agent}

Visual design is highly subjective, yet non-expert users often lack exposure to professional design patterns and must rely heavily on generative models, leading to limited user involvement and generic results. Alternatively, the agent may search the open web for relevant design templates. However, online resources are highly noisy, and the quality of available templates varies substantially. Moreover, many websites impose access restrictions, while current agents still have limited ability to reliably assess template quality and relevance. Thus, web-based retrieval often requires substantial token consumption and long search latency, yet still struggles to identify high-quality templates that closely match user requirements. Therefore, it is essential to build and maintain a high-quality, easily searchable template library covering diverse design categories and scenarios. As shown in Fig.~\ref{fig:method}~(a), we curate a design library from our internal dataset, spanning presentations, e-commerce posters, product detail pages, and infographics. Our design library currently contains $33,354$ templates and continues to grow as we collect new high-quality designs.


With the rapid advancement of foundation models and the growing adoption of harness engineering, platform-based agents such as Codex have become increasingly prevalent, with new capabilities commonly organized as modular skills. Visual design agents should follow the same paradigm. In our system, each template in the large-scale design library can be regarded as a design skill. However, conventional skill loading in systems typically relies on providing the model with brief descriptions of all available skills in advance, which does not scale to a massive design skill library. To address this issue, we introduce three higher-level skills: cataloging, retrieval, and generation.

Specifically, our cataloging skill is designed to support efficient coarse retrieval from a large template library while enabling the library to evolve as new templates are added. As shown in Fig.~\ref{fig:method} (a), it systematically indexes each template along seven ordered facets: \emph{Type}, \emph{Scenario}, \emph{Purpose}, \emph{Domain}, \emph{Subject}, \emph{Visual Style}, and \emph{Color Palette}. These facets respectively describe the visual format, application context, communication objective, broad domain, specific topic, visual style, and dominant colors. For example, a smartphone advertisement may be cataloged as Poster, E-commerce \& Retail Marketing, Product Promotion \& Sales, Consumer Electronics, Smartphone, Modern, and Blue, respectively. This structured organization allows both users and models to quickly narrow down relevant templates through keyword-based retrieval and ensures that newly added templates are consistently placed within the library for future search. We also distill the design style of input template images into a text-based skill, helping generated outputs maintain the template’s visual identity without over-imitation. For the retrieval skill, we adopt a coarse-to-fine retrieval strategy. Based on the user’s requirements and template tags, the system first narrows down the candidate set, then closely examines a small set of promising templates to assess additional design attributes such as layout, information density, text capacity, typography, imagery, and so on. It recommends up to ten templates per round, and users can request fewer. These templates are presented with concise recommendation rationales, substantially reducing the effort required for users to browse and select templates. The generation skill adapts the template to user needs while preserving its style.


Preference memory compares the user's confirmed choices with the alternatives shown in similar past requests. In a set of ten, the first six templates follow the current request alone. Past choices can influence up to four other places among equally suitable candidates (Sec.~\ref{sec:template-recommendation}).
In addition, we develop an interactive interface that allows users to directly search the template library based on their requirements, complementing the automated retrieval process. In practice, our recommendation-based visual design agent complements the design process by offering inspiration and visual options. Users can skip unsuitable templates to avoid compromising the final design.



\vspace{-1mm}
\subsection{Raster Image Decomposition}

Although DesignX can generate high-quality visual designs, its outputs remain raster images and are therefore difficult to edit. In contrast, professional design workflows, such as those in PowerPoint, typically represent designs as editable combinations of raster images, vector graphics, and text. To bridge this gap, DesignX further supports raster image decomposition. Specifically, as shown in Fig.~\ref{fig:method}~(b), we introduce a structured decomposition protocol that guides a VLM to parse each design into six element types: simple vector shapes, vector lines, natural images, complex vector graphics, editable text, and the background. Simple vector shapes, such as polygons and circles in PowerPoint, are usually defined by a small number of geometric parameters and can therefore be directly reconstructed by the VLM through code, preserving editable properties such as fill color, stroke width, and line style in PowerPoint. Vector lines, such as arrows and connectors, are similarly represented with explicit geometric structures and can also be recovered in an editable form in PowerPoint. Natural images refer to photographic or painted content. Complex vector graphics denote intricate digital illustrations that are difficult to faithfully reconstruct through simple code, including highly stylized lettering. Editable text elements are limited to content that can be reliably rendered with standard fonts, while the background represents the underlying design canvas. For each element, the VLM predicts its type and bounding box, with an additional rotation angle for text. It then generates type-specific intermediate representations: OCR text for textual elements, executable code for simple vector shapes and lines, and textual descriptions for natural images, complex vector graphics, and backgrounds, which are subsequently used for reconstruction.


After the VLM parses the design, we use an RGBA-based DiT (illustrated in Fig.~\ref{fig:method} (c)) to handle the complex vector graphics, natural image, and background. Specifically, we crop each target region according to its predicted position and then condition the RGBA-based DiT on the corresponding caption to extract the desired layer content. Compared with methods such as Qwen-Image-Layer, which predict each layer from the full image, our region-based strategy avoids generating large amounts of irrelevant transparent areas. By restricting generation to localized regions, it reduces unnecessary computation and enables more efficient layer reconstruction. Notably, after the RGBA-based DiT extracts complex graphics as raster layers, an optional contour-tracing step converts them to vector paths.

For text elements, we collect $6,279$ font families. Given this large label space, VLMs struggle to accurately identify fine-grained font categories. We therefore introduce a multi-head text attribute predictor (Fig.~\ref{fig:method}~(d)). Since font family is strongly correlated with other typographic attributes, such as font size, letter spacing, and boldness, we jointly predict these attributes within a shared representation rather than modeling them independently. This multi-task formulation allows different attribute heads to exploit their underlying correlations, leading to more coherent and accurate predictions of font family, size, and style. Notably, absolute font size, line spacing, and letter spacing are scale-dependent and cannot be directly predicted from cropped text regions. We therefore normalize these attributes with respect to the corresponding crop size. Given a text crop with height $H_c$ and width $W_c$, an absolute typography attribute $a$ is normalized as $\hat{a} = \frac{a}{\sqrt{H_cW_c}}$,
where $H_c$ and $W_c$ denote the height and width of the original text crop, $a$ denotes the absolute attribute value, and $\hat{a}$ is its normalized representation. Each crop is isotropically resized such that its longer side is 768 pixels and then padded to $768\times768$ for network prediction. Since the normalization is invariant to isotropic resizing, the original absolute attribute can be recovered as $a = \hat{a}\sqrt{H_cW_c}.$

For each text element, the text attribute predictor jointly estimates
the font family, font size, letter spacing, line spacing, and several
binary style attributes, including bold, italic, underline, and
strikethrough. We formulate font-family prediction as a classification
task, continuous attributes as regression tasks, and binary style
attributes as binary classification tasks. The training objective
is:
\vspace{-2mm}
\begin{equation}
\begin{aligned}
\mathcal{L}_{\mathrm{text}}
&= \lambda_{\mathrm{CE}}\mathcal{L}_{\mathrm{CE}}^{\mathrm{font}}
 + \sum_{a\in\mathcal{A}_{\mathrm{reg}}}\mathcal{L}_{\mathrm{L1}}^{a}
 + \sum_{a\in\mathcal{A}_{\mathrm{bin}}}\mathcal{L}_{\mathrm{BCE}}^{a},\\
\mathcal{A}_{\mathrm{reg}}
&= \{\mathrm{fontSize}, \mathrm{letterSpacing}, \mathrm{lineSpacing}\},\\
\mathcal{A}_{\mathrm{bin}}
&= \{\mathrm{bold}, \mathrm{italic}, \mathrm{underline},
      \mathrm{strikethrough}\}.
\end{aligned}
\vspace{-2mm}
\label{eq:text_attr_loss}
\end{equation}
Here, $\mathcal{L}_{\mathrm{CE}}$, $\mathcal{L}_{\mathrm{L1}}$, and
$\mathcal{L}_{\mathrm{BCE}}$ denote the cross-entropy, $L_1$, and
binary cross-entropy losses, respectively. We set
$\lambda_{\mathrm{CE}}=0.1$, while all remaining loss weights are set to $1$.

Our training data consists of $2.2$M real layered designs and $2.1$M synthetic collages. For synthetic data, we build an asset pool containing high-quality RGBA foregrounds, including complex vector graphics and natural images, basic PowerPoint vector shapes and lines with their parameters, and $6{,}279$ vector font families. Backgrounds are sampled from solid-color or gradient vector graphics and natural images. We then randomly compose raster, vector, and text elements by varying their positions, scales, and element-specific attributes, while ensuring that no foreground element fully occludes an underlying element.
Training data is converted into our decomposition protocol for VLM training. For the text attribute predictor and RGBA-based DiT, we further extract the corresponding elements from the decomposition data, resulting in $6$M and $4$M training samples, respectively. The RGBA-based DiT is subsequently distilled with DMD~\citep{dmd} to enable 4-step inference.
We use Qwen3.6-35B-A3B~\citep{yang2025qwen3} as the VLM. The RGBA-based DiT is initialized from Qwen-Image~\citep{qwenimage} and adopts the RGBA VAE from Qwen-Image-Layer, while the text attribute predictor is built upon the Swin Transformer~\citep{liu2021swin}.

Joint training on real and synthetic data performs best. Real designs favor common layouts, fonts, and graphics, creating a domain gap with more diverse AI-generated designs. Synthetic collages narrow this gap through greater compositional and visual diversity. Real data helps the model learn appropriate layer granularity, reducing under- and over-segmentation.

\subsection{Benchmark}
\label{sec:benchmark}
To evaluate the visual design agent, we collect 500 design requests covering common real-world scenarios. Since modern foundation models such as GPT-Image-2 already exhibit strong instruction-following and rendering capabilities, differences in higher-level design quality are often subjective and difficult to capture with predefined metrics. We therefore adopt a human preference evaluation: given a design request and the corresponding outputs from different methods, evaluators are simply asked which result they would prefer to use in that scenario (considering visual appeal, realism, and fit with the intended context).

\begin{figure*}[t]
\centering
    \includegraphics[width=1\linewidth]{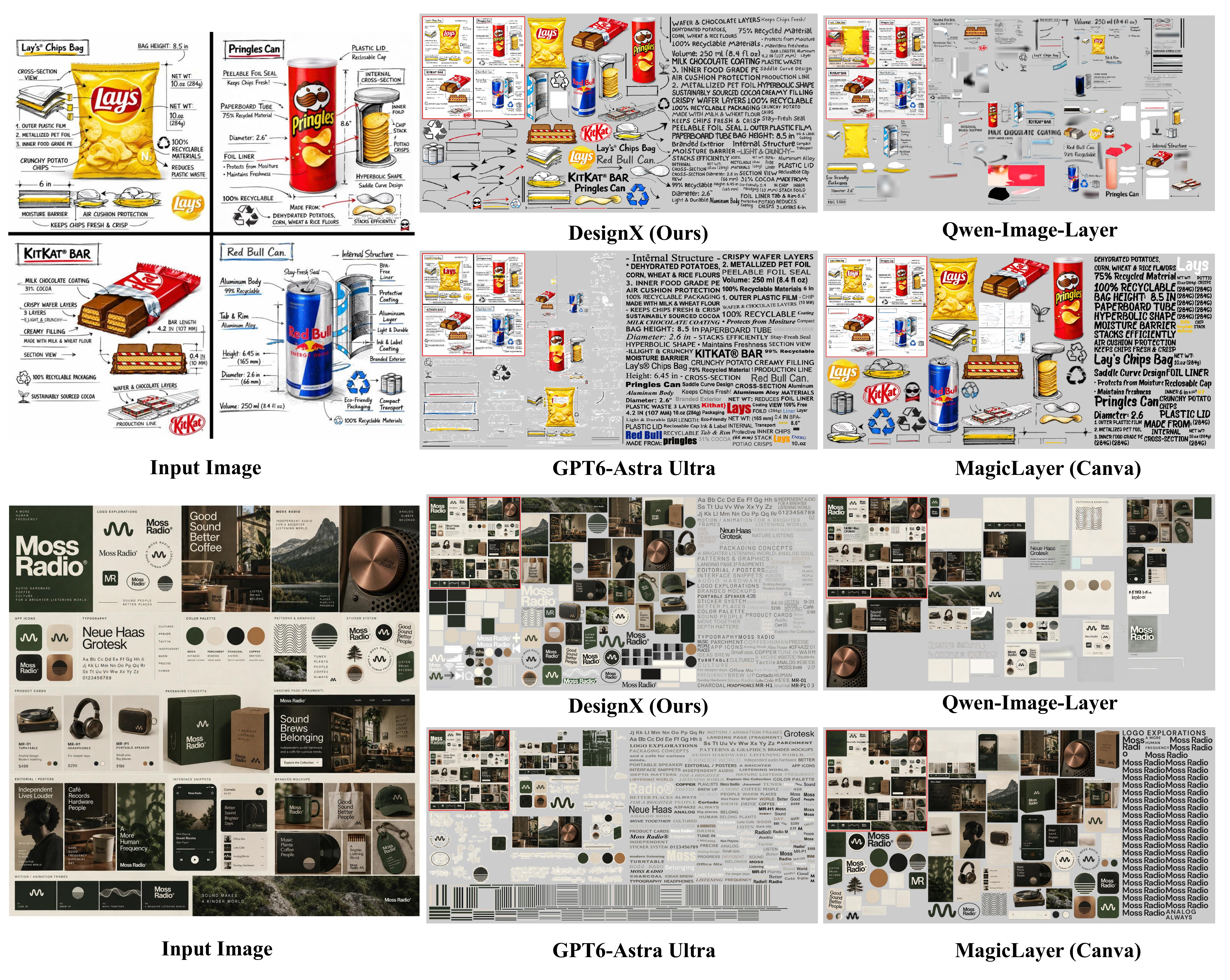}
    \vspace{-8mm}
\captionof{figure}{Raster image decomposition results. DesignX outperforms open-source and commercial baselines. (Zoom in for details.)}
\vspace{-4mm}
\label{fig:decomposition}
\end{figure*}

Existing raster decomposition methods, such as Qwen-Image-Layer, primarily focus on separating an image into multiple RGBA layers. However, practical visual designs also contain editable text, shapes, and line elements, whose reconstruction remains largely unexplored and lacks dedicated evaluation benchmarks. To bridge this gap, we introduce the DesignX decomposition benchmark, consisting of $150$ test samples spanning diverse design scenarios. Our benchmark comprises human-designed and AI-generated visuals collected from the web, reflecting real-world design use cases. More details are in the supplementary material.

Since layered decomposition generally admits multiple valid solutions and thus has no unique ground truth, we develop an evaluation skill based on GPT-6 Astra. The evaluation considers both the number of valid decomposed elements and their reconstruction quality across three element types:
\textbf{(1) Raster layers.} A layer is considered valid if it contains semantically meaningful content rather than spurious artifacts and does not duplicate content already present in other layers. Its reconstruction quality is considered successful if no obvious artifacts or severe blurring are observed.
\textbf{(2) Text layers.} A valid text layer must correspond to an actual text element and must not remain embedded in raster layers. Reconstruction quality is evaluated by comparing its font family, font size, position, letter spacing, line spacing, and other typographic attributes with the source design.
\textbf{(3) Simple vector layers.} A valid vector layer must correspond to an actual simple vector element and must not be duplicated in other layers. Its reconstruction is considered successful when its appearance, color, stroke width, and size approximately match the source element.
Overall, better decomposition extracts more valid editable elements while maintaining reconstruction quality. We also conduct a pairwise human preference study to assess whether the decomposed layers are meaningful and accurately separated. See the supplementary material for details.

\vspace{-2mm}
\section{Experiments}
\vspace{-1mm}


\noindent\textbf{Evaluation on Visual Design Agent.} 
For each design prompt, we compare designs generated directly by GPT-Image-2 with those produced by our visual design agent, which retrieves the best-matching template to guide generation. Following Sec.~\ref{sec:benchmark}, five raters evaluated each pair, yielding 2,500 judgments for the GSB analysis. The first row of Tab.~\ref{tab:design_gsb} shows that raters preferred our agent's designs, demonstrating the benefit of automatic template guidance. Letting users choose a template could further improve design quality and user experience.

We then used our raster image decomposition framework to decompose the generated designs and compared them with vector designs that GPT-Astra coded from scratch. Using the same evaluation protocol and criteria, raters showed a clear preference for the visual quality of our designs, as reported in the second row of Tab.~\ref{tab:design_gsb}.
More visualizations and details are provided in the supplementary material.

\begin{table}[t]
  \centering
  \setlength{\tabcolsep}{1.25pt}

  \makebox[0.40\columnwidth][c]{%
    \begin{minipage}[t]{0.4875\columnwidth}
      \vspace{0pt}
      \centering
      \caption{Design preference.}
      \label{tab:design_gsb}
    \end{minipage}%
  }\hfill%
  \makebox[0.575\columnwidth][c]{%
    \begin{minipage}[t]{0.4875\columnwidth}
      \vspace{0pt}
      \centering
      \caption{Layer decomposition.}
      \label{tab:layer_gsb}
    \end{minipage}%
  }%
  \par\nointerlineskip
  \vspace{-2mm}

  \begin{minipage}[t]{0.40\columnwidth}
    \vspace{0pt}
    \centering
    \footnotesize
    \renewcommand{\arraystretch}{1.333333}
    \begin{tabular*}{\linewidth}{@{\extracolsep{\fill}}lrrr@{}}
      \toprule[0.2em]
      Baseline & Good  & Same  & Bad   \\
      \midrule
      Original & 0.499 & 0.430 & 0.071 \\
      Astra    & 0.792 & 0.135 & 0.073 \\
      \bottomrule[0.2em]
    \end{tabular*}
  \end{minipage}\hfill%
  \begin{minipage}[t]{0.575\columnwidth}
    \vspace{0pt}
    \centering
    \footnotesize
    \renewcommand{\arraystretch}{1}
    \begin{tabular*}{\linewidth}{@{\extracolsep{\fill}}lrrr@{}}
      \toprule[0.2em]
      Baseline           & Good  & Same  & Bad   \\
      \midrule
      Qwen-Image-Layered & 0.802 & 0.078 & 0.020 \\
      Astra              & 0.800 & 0.058 & 0.042 \\
      MagicLayer         & 0.408 & 0.274 & 0.218 \\
      \bottomrule[0.2em]
    \end{tabular*}
  \end{minipage}%
  \par
  \vspace{-7mm}
\end{table}

\begin{table}[t]
  \centering
  \caption{Decomposition performance and inference efficiency}
  \label{tab:decomposition_comparison}
  \label{tab:decomposition}
  \vspace{-2mm}
  \small
  \setlength{\tabcolsep}{1.5pt}
  \renewcommand{\arraystretch}{1.0}
  \begin{tabular*}{\linewidth}{@{\extracolsep{\fill}}lrrrrrr@{\hspace{2pt}}}
    \toprule[0.2em]
    & \multicolumn{1}{c}{\textbf{Time$\downarrow$}} & & \multicolumn{4}{c}{\textbf{Valid layers$\uparrow$}} \\
    \cmidrule(lr){4-7}
    \textbf{Method}
    & \multicolumn{1}{c}{\textbf{(s)}}
    & \textbf{LPIPS$\downarrow$}
    & \textbf{Image} & \textbf{Text} & \textbf{Vector} & \textbf{Total} \\
    \midrule
    Qwen-Image-Layer
    & 366 & 0.2237 & 1,056 & 0 & 0 & 1,056 \\
    \midrule
    GPT6-Astra Ultra
    & 283 & 0.1698 & 14 & 2,338 & 2,045 & 4,397 \\
    MagicLayer
    & -- & 0.1414 & 1,884 & 1,987 & 0 & 3,871 \\
    \textbf{DesignX (Ours)}
    & \textbf{47} & \textbf{0.1382}
    & \textbf{2,150} & \textbf{3,713} & \textbf{2,233} & \textbf{8,096} \\
    \bottomrule[0.2em]
  \end{tabular*}
  \vspace{-4mm}
\end{table}

\begin{table}[t]
  \centering
  \caption{Training data for decomposition (R: real, S: synthetic).}
  \label{tab:data_ablation}
  \vspace{-2mm}
  \small
  \setlength{\tabcolsep}{1.5pt}
  \renewcommand{\arraystretch}{1.0}
  \begin{tabular*}{\linewidth}{@{\extracolsep{\fill}}lccrrrrr@{}}
    \toprule[0.2em]
    & \multicolumn{2}{c}{\textbf{Data}} &
    & \multicolumn{4}{c}{\textbf{Valid layers$\uparrow$}} \\
    \cmidrule(lr){2-3}\cmidrule(lr){5-8}
    \textbf{Method} & \textbf{R} & \textbf{S} & \textbf{LPIPS$\downarrow$}
    & \textbf{Image} & \textbf{Text} & \textbf{Vector} & \textbf{Total} \\
    \midrule
    DesignX V1 & \checkmark &
    & 0.1592 & 2,132 & 1,570 & 1,042 & 4,744 \\
    DesignX V2 & & \checkmark
    & 0.1968 & 1,750 & 2,613 & 1,733 & 6,096 \\
    \textbf{DesignX V3 (Ours)} & \checkmark & \checkmark
    & \textbf{0.1382}
    & \textbf{2,150} & \textbf{3,713} & \textbf{2,233} & \textbf{8,096} \\
    \bottomrule[0.2em]
  \end{tabular*}
  \vspace{-3mm}
\end{table}

\noindent\textbf{Evaluation on Raster Image Decomposition.}
We compare DesignX with the open-source Qwen-Image-Layer and the commercial models MagicLayer and GPT6-Astra Ultra. Quantitative results are reported in Tab.~\ref{tab:decomposition}, using the evaluation protocol in Sec.~\ref{sec:benchmark}. Qwen-Image-Layer only decomposes raster images into raster layers, while MagicLayer additionally supports text but not simple vector graphics. GPT6-Astra Ultra, like DesignX, supports both text and vector decomposition. However, without a dedicated font library and text-attribute predictor, its font reconstruction is less accurate. Its segmentation-based cutouts often produce inaccurate boundaries and leave adjacent elements fused. 

Following the protocol in Sec.~\ref{sec:benchmark}, we conducted pairwise comparisons between each baseline output and its corresponding DesignX output. Three raters independently evaluated each pair and assigned GSB scores, where Good indicates that DesignX outperformed the baseline, Same indicates comparable quality, and Bad indicates that the baseline performed better. As shown in Tab.~\ref{tab:layer_gsb}, DesignX achieved the best overall results, receiving more favorable evaluations across comparisons. This demonstrates its superior ability to generate semantically meaningful layers and accurately separate individual visual elements, resulting in more coherent and well-structured layer decompositions.

Furthermore, as shown in Tab.~\ref{tab:decomposition}, DesignX achieves the lowest LPIPS and the largest numbers of valid image, text, and vector layers, indicating better reconstruction consistency and more complete decomposition. It also requires substantially less inference time per image than existing open-source and commercial methods.
Qualitative results in Fig.~\ref{fig:decomposition} further support these observations. Qwen-Image-Layer often leaves multiple elements entangled in the same layer, while MagicLayer suffers from blurry reconstruction and missed layers. GPT6-Astra Ultra provides stronger multimodal understanding, but its segmentation-based extraction and weaker font matching still limit separation quality in complex foreground-background regions.




\noindent\textbf{Collage Synthetic Data and Real Data.}
As shown in Tab.~\ref{tab:data_ablation}, real data particularly benefits image layer decomposition, while synthetic data contributes more to text and vector reconstruction. We attribute this to differences in their distributions. Real data is generally higher quality, but strong biases in text styles and geometric layouts can limit generalization to rare patterns. Synthetic data offers more balanced and diverse element combinations, improving robustness across a wider range of distributions.

\noindent\textbf{Validation on Multi-head Text Predictor.}
As shown in Tab.~\ref{tab:multi-head}, we compare our multi-head text predictor, which jointly predicts font family, font size, letter spacing, line spacing, boldness, and italics, with independent per-attribute networks. To ensure a fair comparison, we approximately match the overall parameter budgets, while allocating relatively larger models to the independent predictors for the more challenging tasks of font family and font size estimation. Our joint prediction scheme improves accuracy across all attributes. We attribute these gains to the strong correlations among typographic properties. For example, font family and size are closely related to character appearance, while letter spacing and line spacing are jointly reflected in the overall text arrangement. Jointly modeling these attributes allows their predictions to share complementary visual cues and mutually constrain one another, leading to accurate and coherent typography reconstruction.

\begin{table}[t]
  \centering
  \caption{Comparison of independent text predictors (Indep.) and our multi-head text predictor (Ours, 87.9M). AC: accuracy; RE: relative error. Scores are in percent.}
  \label{tab:multi-head}
  \vspace{-2mm}
  \small
  \setlength{\tabcolsep}{1.1pt}
  \renewcommand{\arraystretch}{1.0}
  \begin{tabular*}{\linewidth}{@{\extracolsep{\fill}}llrrr@{}}
    \toprule[0.2em]
    \textbf{Attribute} & \textbf{Predictor} & \textbf{Param}
    & \textbf{Indep.} & \textbf{Ours} \\
    \midrule
    Font family (AC)$\uparrow$ & Text Predictor (V1) & 25.0M & 93.25 & \textbf{93.73} \\
    Font size (RE)$\downarrow$ & Text Predictor (V2) & 15.0M & 5.74 & \textbf{1.28} \\
    Letter spacing (RE)$\downarrow$ & Text Predictor (V3) & 15.0M & 6.68 & \textbf{2.97} \\
    Line spacing (RE)$\downarrow$ & Text Predictor (V4) & 15.0M & 2.19 & \textbf{0.76} \\
    Strikethrough (AC)$\uparrow$ & Text Predictor (V5) & 10M & 100.0 & \textbf{100.0} \\
    Underlined (AC)$\uparrow$ & Text Predictor (V6) & 10M & 100.0 & \textbf{100.0} \\
    Bold (AC)$\uparrow$ & Text Predictor (V7) & 10M & 94.35 & \textbf{98.40} \\
    Italic (AC)$\uparrow$ & Text Predictor (V8) & 10M & 97.71 & \textbf{99.16} \\
    \bottomrule[0.2em]
  \end{tabular*}
  \vspace{-3mm}
\end{table}

\begin{table}[t]
  \centering
  \caption{VLM versus our multi-head text predictor (Ours, 87.9M). Scores are percentages: AC$\uparrow$ (accuracy); RE$\downarrow$ (relative error).}
  \label{tab:vlm}
  \vspace{-2mm}
  \normalsize
  \setlength{\tabcolsep}{1pt}
  \renewcommand{\arraystretch}{1.0}
  \begin{tabular*}{\linewidth}{@{\extracolsep{\fill}}lrr@{\hspace{7pt}}lrr@{}}
    \toprule[0.2em]
    \textbf{Attribute} & \textbf{VLM} & \textbf{Ours}
    & \textbf{Attribute} & \textbf{VLM} & \textbf{Ours} \\
    \cmidrule(lr){1-3}\cmidrule(lr){4-6}
    Font family$\uparrow$ & 57.90 & \textbf{93.73}
    & Strikethrough$\uparrow$ & 94.67 & \textbf{99.60} \\
    Font size$\downarrow$ & 10.59 & \textbf{1.28}
    & Underlined$\uparrow$ & 92.18 & \textbf{99.85} \\
    Letter spacing$\downarrow$ & 14.30 & \textbf{2.97}
    & Bold$\uparrow$ & 90.05 & \textbf{98.40} \\
    Line spacing$\downarrow$ & 8.82 & \textbf{0.76}
    & Italic$\uparrow$ & 90.12 & \textbf{99.16} \\
    \bottomrule[0.2em]
  \end{tabular*}
  \vspace{-5mm}
\end{table}

\noindent\textbf {Comparison on Text Predictor and VLM.}
As shown in Tab.~\ref{tab:vlm}, we compare two schemes for text attribute prediction: directly predicting typographic attributes (e.g., font family and size) with a VLM, and using a dedicated text attribute predictor. On our benchmark, the specialized text attribute predictor consistently outperforms the VLM in both large-scale font classification and fine-grained attribute regression, such as font size prediction. This is because VLMs are better suited for tasks requiring high-level understanding and flexible output, such as layer decomposition planning and code generation. In contrast, text attribute prediction is essentially a visual classification and regression problem, where a dedicated predictor achieves higher accuracy with greater efficiency.

\vspace{-2mm}
\section{Conclusion}
\vspace{-1mm}
We introduce DesignX to make professional visual design more accessible and AI-generated designs editable in existing tools. We build and maintain a high-quality template library spanning diverse design categories and use cases. Three skills---cataloging, retrieval, and generation---organize templates by structured attributes, retrieve them through coarse-to-fine search, and adapt them to user requests. Preference memory summarizes past requests and template selections to improve recommendation relevance.
To make raster outputs editable, we further study raster image decomposition. DesignX decomposes raster designs into a unified representation of raster elements, vector graphics, and text. A VLM parses designs using a structured protocol and generates code for simple vector shapes. An RGBA-based DiT uses layer descriptions to extract complex assets and reconstruct occluded regions, while a multi-head transformer predicts typographic attributes. We introduce synthetic collage data to improve robustness and generalization. Experiments demonstrate DesignX's effectiveness in visual design and raster image decomposition.

\appendix
\section*{Appendix}

We first describe the template library and the recommendation process. We then present the benchmarks and visual comparisons.

\textbf{(1)} We present our system for the collaborative development and online retrieval of template skills at scale (Sec.~\ref{sec:skills-at-scale}).

\textbf{(2)} We show how a user's past choices affect which templates appear in a new recommendation (Sec.~\ref{sec:template-recommendation}).

\textbf{(3)} We provide more details on the visual design benchmark and its evaluation criteria (Sec.~\ref{sec:visual-design-benchmark}).

\textbf{(4)} We provide more details on the decomposition benchmark and its evaluation criteria (Sec.~\ref{sec:decomposition-benchmark}).

\textbf{(5)} We compare the visual design outputs of DesignX and two baselines (Sec.~\ref{sec:Visual Design Agent}).

\textbf{(6)} We compare layer decomposition results across different methods (Sec.~\ref{sec:Decomposition Cases}).

\textbf{(7)} We provide additional comparisons with SVG generation models (Sec.~\ref{sec:svg}).

\section{Managing a Large Library of Template Skills}
\label{sec:skills-at-scale}

\begin{figure*}[!t]
\centering
\includegraphics[width=\linewidth]{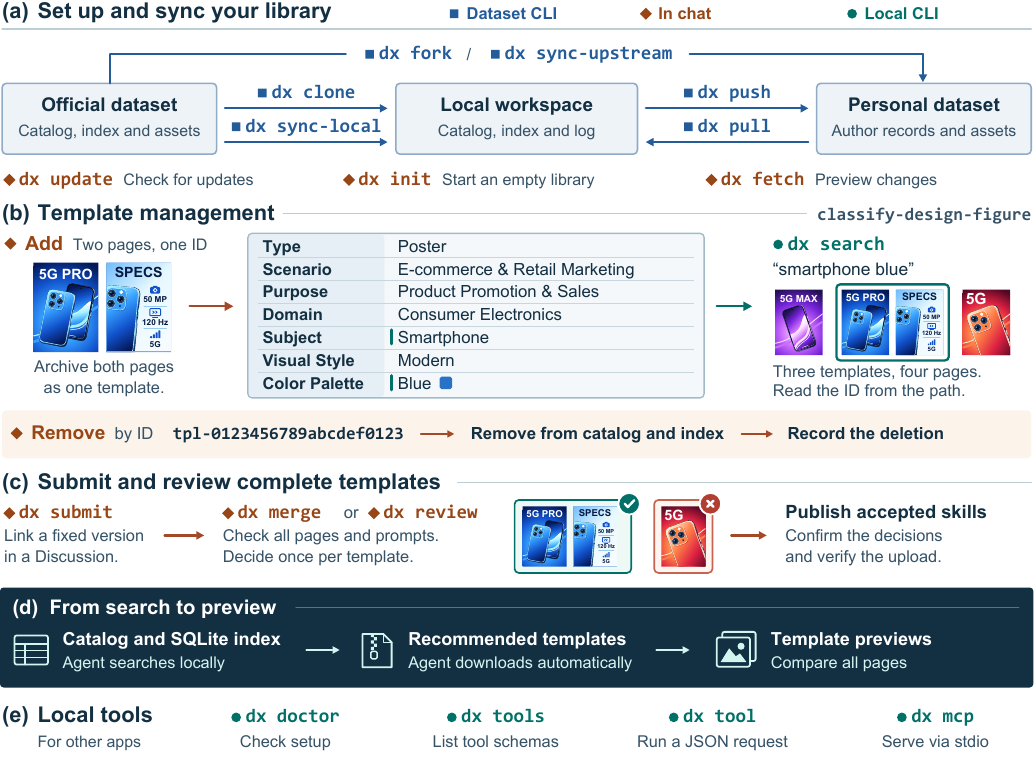}
\caption{\textbf{A guide to the DesignX template library.} (a) Set up a local library and keep it in sync. (b) The smartphone example from Sec.~\ref{sec:design_agent} shows how to add and find a template. Several designs can share the same keywords, so removal uses the full template ID. (c) Review both pages together. (d) The agent downloads recommended templates and shows every page. (e) Connect other applications.}
\label{fig:skill-library}
\end{figure*}

\noindent We built a system for the collaborative development and online retrieval of template skills at scale. Three practical problems motivated this work.

\smallskip
\noindent\textbf{1. Maintaining a large skill library.}
A library can grow to hundreds of thousands or even millions of skills. Each skill typically takes up 1--30~MB. At an average of 5~MB per skill, a million skills would occupy about 5~TB. Maintaining a collection of this size in a single GitHub repository is impractical.

\smallskip
\noindent\textbf{2. Searching the library.}
Most users cannot store and search such a large collection on their own computers. They need a fast, low-cost way to search online without signing in, running a server, or managing files themselves.

\smallskip
\noindent\begin{minipage}[t]{\linewidth}
\textbf{3. Reviewing a skill.}
Code reviewers often inspect each change line by line. For a skill, what matters is how well it works as a whole. Reviewers therefore check all pages and prompts together and make one decision per template.
\end{minipage}\par

\smallskip
\noindent We host the code on GitHub and the templates on Hugging Face and ModelScope. Users describe what they need. The agent searches the local index and \textbf{automatically downloads the templates it recommends} (Fig.~\ref{fig:skill-library}(d)).

Our system can also be extended to support other large-scale collaborative skill development projects and online skill search.

\textit{Next, we’ll walk through how to use the system. Some of the underlying steps may be tricky at first, so we’ve packaged the commands into reusable skills to make the system easier to use. You can simply tell Codex what you want in plain language, and it will run the appropriate commands for you.} For example, you can ask it to add a template, remove an existing one, or submit a template to the official project.


\subsection{Set Up and Sync Your Library}
In Fig.~\ref{fig:skill-library}(a), \texttt{dx~clone} sets up the catalog, SQLite index, and local operation log.

\textbf{Start your own collection.}
In chat, use \texttt{dx~init} for an empty local library. To build on the official collection, sign in and run \texttt{dx~fork}. It copies the catalog and index to your personal dataset, with links to the original files.

\textbf{Get updates.}
In chat, \texttt{dx~update} checks for changes to the code and the templates. To see which templates changed, ask for \texttt{dx~fetch}. This compares the new records with your copy and lists the affected IDs without changing your working files.
 To bring official changes into your local library, run \texttt{dx~sync-local}. To bring them into your personal dataset, run \texttt{dx~sync-upstream}. Both preserve your additions and support \texttt{-{}-dry-run} for a preview.

\textbf{Switch computers.}
Run \texttt{dx~push} to publish your records, previews, and template bundles to your personal dataset. On another computer, run \texttt{dx~pull} to merge its records into the local library. If edits conflict, the command reports the conflict and leaves your local records intact.

\subsection{Template Management}
\label{sec:dx-find}
The \texttt{classify-design-figure} skill handles all three operations in Fig.~\ref{fig:skill-library}(b). The seven labels used to file the ad also help other people find it.

\textbf{Add.}
Put \texttt{01-cover.png} and \texttt{02-specs.png} in a folder named \texttt{phone-ad}. Ask the agent, ``Save both pages in \texttt{phone-ad} as one template and give me its ID.'' The agent describes each page in \texttt{SKILL.en.md} and saves the labels in \texttt{metadata.json}. The two images, in page order, determine the ID. Correcting a label leaves the ID unchanged.

The first three rows in (b) describe a poster promoting a product in an online store. The domain is \emph{Consumer Electronics}, the subject is \emph{Smartphone}, and the style and color are \emph{Modern} and \emph{Blue}. Finer details, such as the three rear cameras, go in \texttt{content\_keywords}.

The agent stores the template path under these seven labels in \texttt{catalog.json}, updates the SQLite search index, and records the addition in \texttt{operations.json}.

\textbf{Search.}
In the \texttt{dx~search} example, \texttt{smartphone} matches the subject and \texttt{blue} matches the color. A red phone can still appear because it matches one keyword. The \texttt{matched} field shows why each result appeared.

To narrow the selection, ask the agent, ``Show me only blue smartphone posters for an online store.'' The agent can filter by type, scenario, subject, and color before checking the layouts.

\textbf{Remove.}
Copy the ID returned at import or the last part of \texttt{skill\_path} in a search result. Say ``Remove template \texttt{tpl-0123456789abcdef0123} from my local library,'' replacing the example ID with yours. The agent removes the entry from the catalog and SQLite index and logs a \texttt{delete} event with the old path in \texttt{operations.json}. It keeps the original images and leaves the remote dataset unchanged.

\subsection{Submit and Review Complete Templates}
\textbf{For contributors.}
To share your work, use \texttt{dx~submit} in chat (Fig.~\ref{fig:skill-library}(c)). The agent collects all eligible new templates in your workspace. It leaves out removed templates and those already in the official library. It opens a Discussion on Hugging Face or an issue on ModelScope with a link to the submitted version. You can keep editing your copy while the maintainer reviews that version.

\textbf{For maintainers.}
In chat, type \texttt{dx~merge} or its alias \texttt{dx~review} followed by the Discussion or issue URL. In the private gallery, check each template's labels, images, and instructions. For the blue ad, check that the second prompt puts the camera resolution under the camera icon and the refresh rate under the screen icon. Accept or reject the two pages together. You can leave other templates for later.

Wait for the gallery to save your choices. Reply \texttt{continue} in chat to authorize publication. The agent checks the accepted skills and publishes them with the updated catalog, indexes, and previews. It then verifies the uploaded files and records the published version in the private review log.

\subsection{Preview Every Page}
Ask the agent, ``Recommend blue smartphone ads and show every page of each template.'' The agent reuses local copies and automatically downloads any missing ZIPs for the shortlisted templates (Fig.~\ref{fig:skill-library}(d)). You can compare all pages, grouped by template ID, and choose a design in chat.

The three templates in Fig.~\ref{fig:skill-library}(b) have four pages in all. The purple and red ads each use one page. The blue ad shows the phone on one page and its specifications on the next.

For the blue ad, give the agent the photo and copy. Ask it to keep the phone large on the cover and put the camera, display, and network details in separate rows on page two.


\section{How DesignX Recommends Templates}
\label{sec:template-recommendation}

Suppose a shop asks for a blue smartphone poster. The user picks a design with a large phone, a short headline, and wide margins. What should DesignX remember? Blue was part of the request. If every poster showed a large phone, the choice tells us little about product size. But if the user repeatedly picks the roomiest design from a mix of layouts, that pattern may help us choose between two equally suitable posters next time.

\subsection{Which templates fit the request?}
We follow the smartphone example in Sec.~\ref{sec:skills-at-scale}. The agent maps the request to the catalog vocabulary, keeping the original wording for the artwork. It follows matching branches through type, scenario, purpose, domain, subject, style, and palette. If the shop specifies blue but leaves the style open, every style remains available when the agent checks the palette.

At each specified level, the agent keeps up to ten distinct relevant labels per pass across all active branches. Direct matches come first. If equally good labels compete for the last places, the agent samples among them without replacement. It can revisit the remaining labels and broaden optional criteria if too few candidates survive. The shop's explicit requirements still apply.

The agent merges results by template ID, removes options already shown for this request, and inspects every preview page. A poster may have the right color yet leave too little room for the headline. The agent ranks candidates by how well they serve the brief, placing full matches ahead of designs that need adaptation. This gives us a list we can show even on a user's first visit.

\subsection{Which past choices matter today?}
When the user confirms a template, DesignX records the time, the structured request, the selected template, and the alternatives actually shown, including their visual attributes. This history stays local to the user. Asking for another set creates no preference record.

We compare requests of the same design type. Let $J$ contain the fields specified in the current request. For a past choice $i$, $m_{ij}\in[0,1]$ measures how well field $j$ matches. An exact match scores one and a missing past value scores zero. Related terms can receive partial credit. We compute
\begin{equation}
 c_i=\frac{\sum_{j\in J}a_jm_{ij}}{\sum_{j\in J}a_j},
 \qquad w_i=c_i^2\,2^{-t_i/90},
 \label{eq:dx-context}
\end{equation}
where $t_i$ is the age of the choice in days. The weights $a_j$ are 20 each for type, scenario, and purpose, 15 each for domain and subject, 10 for aspect ratio, and 5 each for audience, language, page count, and copy length. An identical request from 90 days ago has weight $0.5$. A choice made today for a less similar request with $c_i=0.6$ has weight $0.36$. The older choice can therefore matter more.

We retain the ten strongest eligible comparisons at their weights $w_i$, sharing the last places equally in a tie. If the remaining weights sum to $T$, we multiply them by $2/(8+T)$. Their total contribution stays below two full votes. This lets a recurring pattern survive beyond the first ten comparisons while limiting the influence of a long history. We write $u_i$ for the resulting weight.

\subsection{What did the user have a choice about?}
We compare seven visual attributes. Style and layout each receive weight $0.20$, palette, typography, and imagery each receive $0.15$, information density receives $0.10$, and text capacity receives $0.05$. We skip attributes required by either request. For example, a brand rule requiring blue gives us no evidence of a personal color preference.

For layout, we can compare where the phone sits, how much space surrounds it, and whether the eye reaches the title or the price first. For typography, we compare corresponding text roles, including weight, line spacing, and the size of the title relative to the body. We count separate groups of information for density and estimate how many lines of copy fit legibly for text capacity.

Each comparison yields a similarity between zero and one. For two whitespace fractions $p$ and $q$, we use $1-|p-q|$. For two positive title-to-body size ratios, we divide the smaller by the larger. We compare boxes by intersection over union and reading orders by the fraction of shared pairs in the same order. We average measurements within each group, then average the groups. A description can also carry a semantic similarity when one is available.

Let $x$ be a new candidate, $y_i$ the earlier choice, and $A_{if}$ the other options shown then that we can compare on attribute $f$. For each alternative $z$, we use only measurements shared by all three designs. The average advantage is
\begin{equation}
 d_{if}(x)=\frac{1}{|A_{if}|}\sum_{z\in A_{if}}
 \bigl[s_f(x,y_i)-s_f(x,z)\bigr].
 \label{eq:dx-contrast}
\end{equation}
Here $s_f$ denotes similarity on those shared measurements. If every option had the same margins, the margin terms cancel. An unchosen poster serves as a comparison for that round. The user may still want it for another job.

When the user saw just one option, we skip that round. Older records that lack a display history can still contribute direct similarity to the chosen design, with a combined weight below half a vote.

\subsection{How much evidence is enough?}
Let $r_{if}$ be the fraction of alternatives we could compare. We omit empty comparisons and zero differences. For a given candidate, set $h_{if}=u_i r_{if}$. The support $H_f$ and the bonus $b_f$ for attribute $f$ are
\begin{equation}
 H_f=\sum_i h_{if},\qquad
 b_f=\frac{\bigl[\sum_i h_{if}d_{if}(x)\bigr]_+}{3+H_f},
 \label{eq:dx-evidence}
\end{equation}
where $[a]_+=\max(0,a)$. The three neutral votes in the denominator keep a single choice from dominating. Opposing choices can cancel, while consistent choices of different templates reinforce one another.

We use the same set $F$ of attributes for every candidate. An attribute enters $F$ if it gives a nonzero difference for any eligible candidate. With visual weights $v_f$ as given above, the preference score is
\begin{equation}
 P(x)=\frac{\sum_{f\in F}v_f b_f}{\sum_{f\in F}v_f}.
 \label{eq:dx-preference}
\end{equation}
A missing bonus counts as zero. If $F$ is empty, we use the request alone. Otherwise, a score of at least $0.04$ qualifies a candidate for personalization.

\textbf{Worked example.}
Suppose whitespace is the only informative measurement. In an earlier round the user chose a poster with $45\%$ whitespace over two with $10\%$ and $20\%$. A new poster K with $45\%$ whitespace scores $1$, $0.65$, and $0.75$ against those three posters. Its advantage is $1-(0.65+0.75)/2=0.30$. With identical requests and complete observations, one choice 90 days ago gives $P(\mathrm{K})=0.5\times0.30/(3+0.5)\approx0.0429$.

\begin{center}
\small
\setlength{\tabcolsep}{3pt}
\begin{tabular*}{\linewidth}{@{\extracolsep{\fill}}lrrl@{}}
\toprule
Past choices & $H_f$ & $P(\mathrm{K})$ & Qualifies? \\
\midrule
180 days ago only & 0.25 & 0.0231 & No \\
90 days ago only  & 0.50 & 0.0429 & Yes \\
Both rounds       & 0.75 & 0.0600 & Yes \\
\bottomrule
\end{tabular*}
\end{center}
The two rounds can involve entirely different posters with the same whitespace fractions. Even the older choice, too weak to qualify K on its own, raises the combined score from $0.0429$ to $0.0600$. These illustrative scores measure support for including K.

\subsection{Which templates make the final list?}
Suppose twelve posters A through L all meet the brief, in that order. Without history, the user sees A through J. In a list of ten, DesignX reserves the first six places for A through F. If only K qualifies, it fills one of the four open places. The agent fills the rest in request order and shows A through I, followed by K. If K needed adaptation, it could never displace a fully suitable J.

The number of places open to personalization depends on the evidence. Among qualifying candidates, we take the largest $H_f$ for an attribute with a positive bonus, round it to the nearest integer, and limit it to one through four. If none qualify, the request alone determines the list.

Within each fit level, we select one candidate at a time. Let $R(x)$ be the highest weighted visual similarity between $x$ and any template already selected. We pick the candidate with the highest $P(x)(1-0.35R(x))$. This gives a different layout a chance when the list already contains several similar designs. We display the selected templates in their original request order. The user can then choose one for generation or ask for a fresh set.

\section{Visual Design Benchmark}
\label{sec:visual-design-benchmark}

\begin{figure}[!t]
    \centering
    \includegraphics[width=\columnwidth]{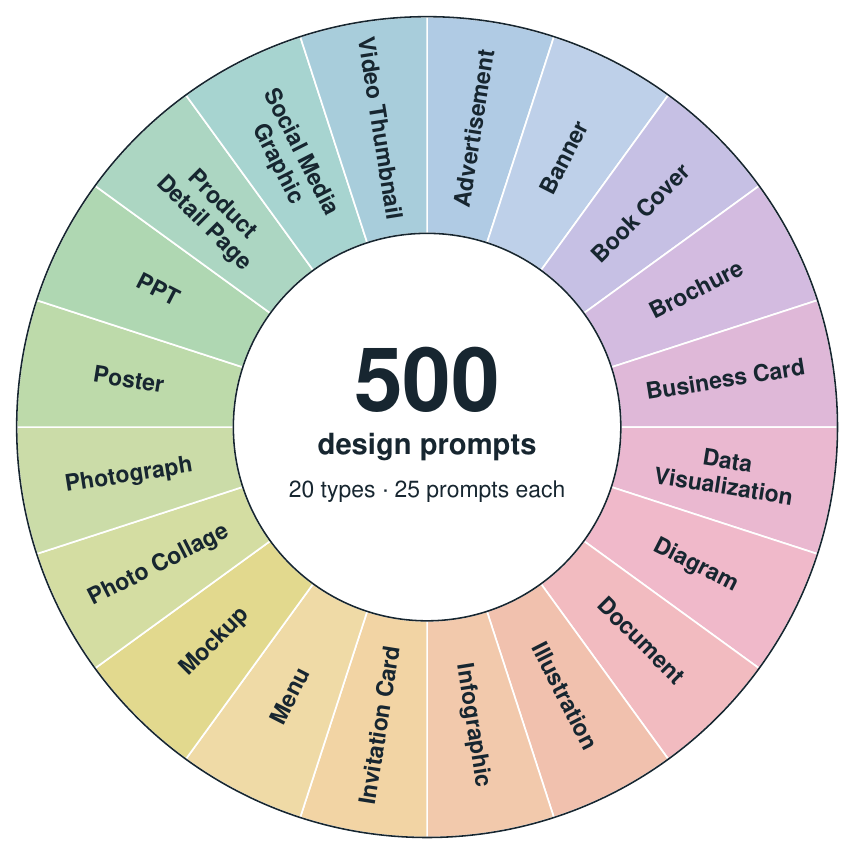}
    \caption{The category distribution of our visual design benchmark.}
    \label{fig:style-skill-benchmark-types}
\end{figure}

Our visual design benchmark comprises 500 real-world requests spanning diverse design categories. Fig.~\ref{fig:style-skill-benchmark-types} shows the category distribution, and Tab.~\ref{tab:style-skill-prompt-examples} provides sample requests.

Recently, SOTA foundation models such as GPT Image 2 follow instructions and render designs reliably, so differences in design quality often come down to subjective judgments that predefined metrics struggle to capture. We therefore evaluate designs through human preference. For each request, we compare the model’s direct output with the design produced by our visual design agent after template retrieval. Five designers compare the two outputs and indicate which design they would use in the given scenario, considering both visual appeal and functional fit. 
For each comparison, evaluators select G if they prefer our visual design agent’s output, S if the two outputs are of similar quality, or B if they prefer the base model’s direct output.


\begin{table*}[!tp]
    \centering
    \begin{tcolorbox}[colback=black!2,colframe=black!35,boxrule=0.45pt,arc=2pt,
                      left=5pt,right=5pt,top=4pt,bottom=4pt]
        \small
        \setlength{\parindent}{0pt}
        \setlength{\parskip}{0.5em}
        \textbf{Poster.} Make a Mid-Autumn Festival greeting poster for our community center's social media. Use the title `Together' and the subtitle `Mid-Autumn Festival,' with two friendly round mooncake characters. I'd like it to feel warm and soft, with very little text.

        \textbf{PPT.} Make one opening PowerPoint slide for Mo Jing, a contemporary ceramics studio. It introduces ceramic candle holders and quiet evening rituals at home to visitors at a craft fair, with a calm, welcoming feel.

        \textbf{Business Card.} Make a two-sided business-card presentation for Ebb Motion, a fictional kinetic sculpture studio, for my portfolio. Include Inez Stone, art director, and ebbmotion.example, and show the identity and information faces together.

        \textbf{Mockup.} Create an exterior-sign mockup for a fictional landscape design practice called Third Leaf Studio, focused on small gardens and courtyards. Include `Gardens \& Courtyards' and a simple white lettermark on a dark metal sign mounted to a textured masonry entrance. I need it as a launch-website hero image.

        \textbf{Diagram.} I need a graduate lecture diagram showing how a GraphSAGE model classifies a whole graph. Start with node features and connectivity, pass through five mean-aggregation GraphSAGE-ReLU stages, then global mean pooling and an MLP. Label the final output as class logits, not a measured prediction.

        \textbf{Data Visualization.} I need a chart for a public-health statistics handout using fictional respiratory-condition case counts: influenza 120, asthma 100, bronchitis 90, pneumonia 70, COPD 40, and pertussis 30. Show the counts and cumulative percentages together, and label the data as an illustrative classroom example.

        \textbf{Illustration.} Our mythology reading group needs a dramatic illustration of Demeter and Persephone for a digital feature. Focus on their farewell as Persephone prepares to enter the underworld, making the mother-daughter relationship and the sorrow of separation easy to feel.

        \textbf{Infographic.} I need a community-center infographic on everyday foot care. Show three steps: wash gently with mild soap and lukewarm water, dry thoroughly including between the toes, then apply moisturizer to the heels and soles, avoiding the spaces between toes. Make the routine welcoming and easy to follow.

        \textbf{Menu.} Make a Japanese coffee-and-dessert menu study: café latte, cappuccino, iced latte and iced mocha \textyen{}620 each; cold-brew coffee and iced Americano \textyen{}550 each. Desserts: coffee roll cake, caramel cheesecake and mocha chocolate cake \textyen{}770 each; espresso ice-cream parfait \textyen{}1,250. It's for my café design portfolio, not a live offer.

        \textbf{Photograph.} I need a photographic image for a manufacturing training brochure showing an industrial vacuum gripper lifting a flat glass panel. Make the suction cups and their contact with the glass easy to understand, with the action as the focus rather than a diagram or labels.

        \textbf{Product Detail Page.} Design an editorial detail image for the fictional Fieldwork vest sewing pattern on our sewing shop's website. Highlight the boxy, unlined utility cut, V-shaped neckline and patch pockets, using a brown cotton sample worn over a plain T-shirt.

        \textbf{Video Thumbnail.} Create a cinematic thumbnail for my film-discussion video about The Guardian (2006). Focus on Coast Guard rescue swimmers and use the film title with the short line Courage \& Rescue, making the topic recognizable without presenting it as an official movie poster.
    \end{tcolorbox}
    \caption{Example input prompts from 12 categories of the visual design benchmark.}
    \label{tab:style-skill-prompt-examples}
\end{table*}


\section{Decomposition Benchmark}
\label{sec:decomposition-benchmark}

\begin{figure}[!tp]
    \centering
    \includegraphics[width=\columnwidth]{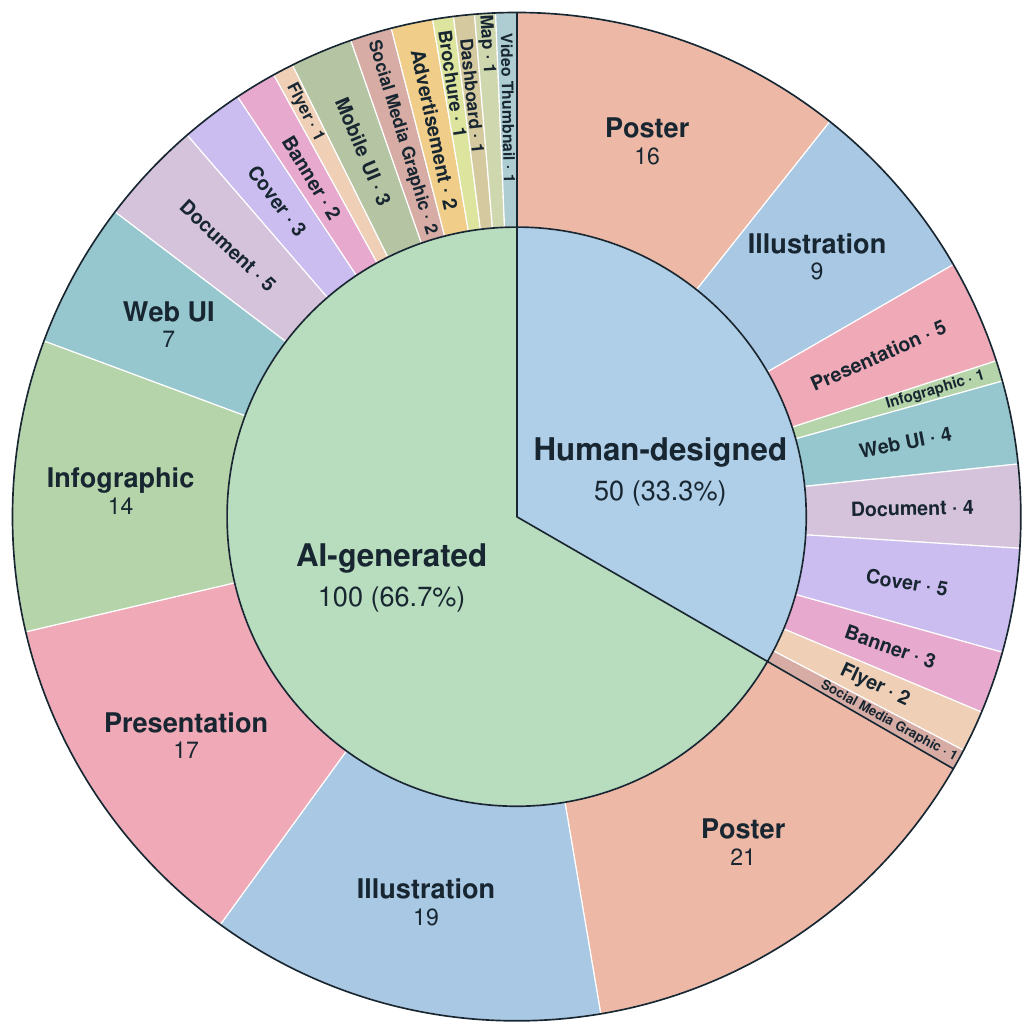}
    \caption{The composition of the DesignX decomposition benchmark. The inner sectors show the two source groups. The outer ring shows the visual-form types within each group, with counts marked in the sectors.}
    \label{fig:decomp-benchmark-source-type}
\end{figure}

\begin{figure*}[!p]
    \centering
    \includegraphics[width=\textwidth]{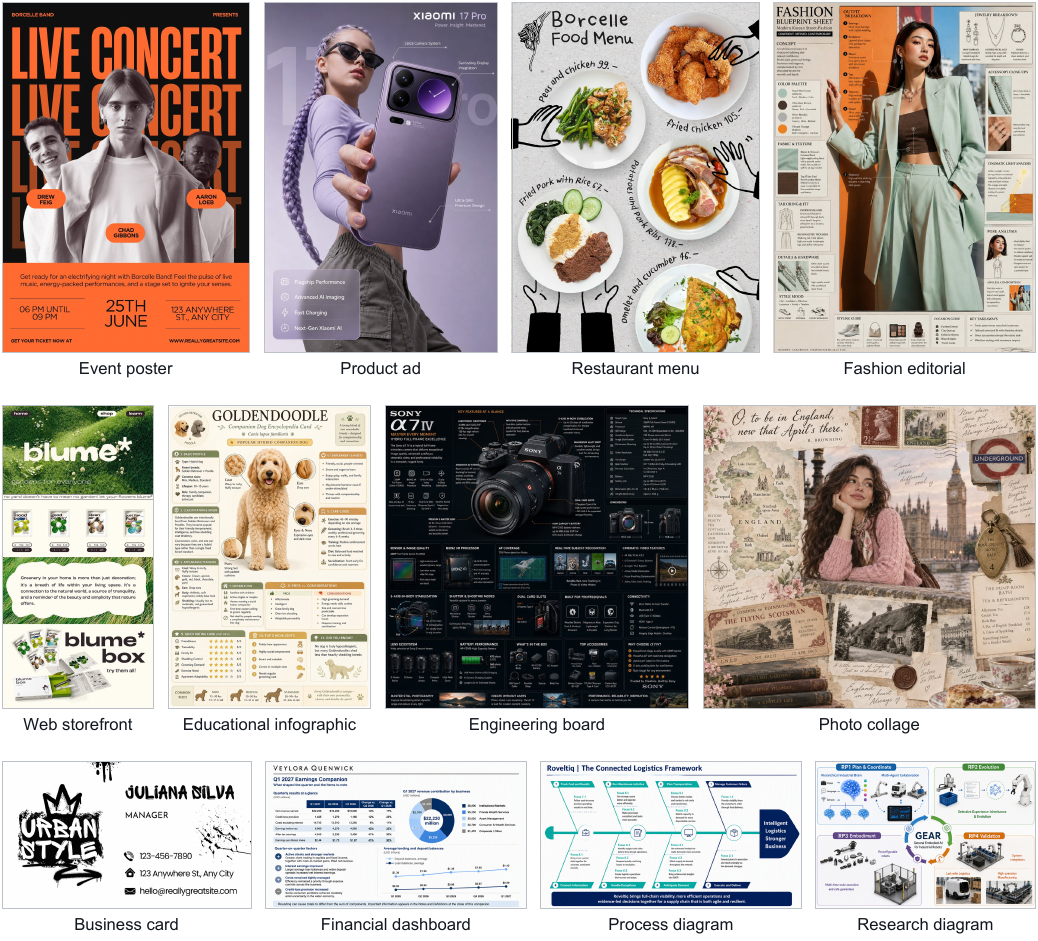}
    \caption{Examples from the DesignX decomposition benchmark, spanning different design formats, aspect ratios, and layouts.}
    \label{fig:decomp-benchmark-examples}
\end{figure*}

We built the layer decomposition benchmark from a diverse set of real-world design images collected online to evaluate model performance in practical settings. The decomposition benchmark comprises $150$ raster designs, including $50$ human-designed and $100$ AI-generated inputs. Fig.~\ref{fig:decomp-benchmark-source-type} shows the distribution of visual-form types within each source group. Fig.~\ref{fig:decomp-benchmark-examples} shows sample test images from our Layer Decomposition Benchmark.


We use two evaluation protocols for layer decomposition. The first uses GPT-6 Astra to evaluate the decomposed layers automatically. We observe five common failure modes in existing methods (Sec.~\ref{sec:Decomposition Cases}).
\begin{enumerate}
    \item Text remains embedded in the other layers, preventing users from editing it independently.
    \item Raster elements are incompletely separated and remain in the background or in unrelated layers, making them difficult to edit independently.
    \item Extracted raster layers exhibit visible distortion, artifacts, or severe blurring.
    \item Reconstructed text differs noticeably from the source in font family, size, position, color, letter spacing, or line spacing.
    \item Simple shapes and lines are lost or remain embedded in raster layers, preventing users from editing their properties in professional design software.
\end{enumerate}

The automated evaluation measures both the number of valid decomposed elements and their reconstruction quality. The valid layer count captures how completely a method separates the source design, including elements that might otherwise remain embedded in the background or in unrelated layers. The quality assessment checks whether each recovered layer forms a coherent, independently editable design element and how faithfully it reproduces the corresponding element’s original appearance and attributes.
\textbf{(1) Raster layers.} A raster layer is valid if it contains semantically meaningful content that is distinct from the content of other layers. Its reconstruction is successful if it preserves the appearance of the source element without obvious artifacts or severe blurring.
\textbf{(2) Text layers.} A text layer is valid if it corresponds to an actual text element in the source design and that text is fully separated from the raster layers. We assess reconstruction quality by comparing the font family, font size, position, color, letter spacing, line spacing, and other typographic attributes with the source design.
\textbf{(3) Simple vector layers.} A vector layer is valid if it corresponds to a simple shape or line in the source design and that element appears only in that layer. Its reconstruction is successful if its overall appearance, color, stroke width, and size closely match those of the source element.
Overall, better decomposition extracts more valid editable elements while maintaining reconstruction quality.


To complement the automated evaluation, we conduct a pairwise human preference study. For each source design, evaluators compare the decompositions produced by DesignX and a baseline. They consider whether the recovered layers represent meaningful elements, the accuracy and quality of layer separation, the fidelity of text reconstruction, and how closely the overall reconstruction matches the source. Evaluators record one GSB preference per comparison, selecting G if they prefer DesignX, S if the results are comparable, or B if they prefer the baseline.

\section{Visual Comparison of Design Outputs}
\label{sec:Visual Design Agent}
\begin{figure*}[!p]
    \centering
    \includegraphics[width=\textwidth]{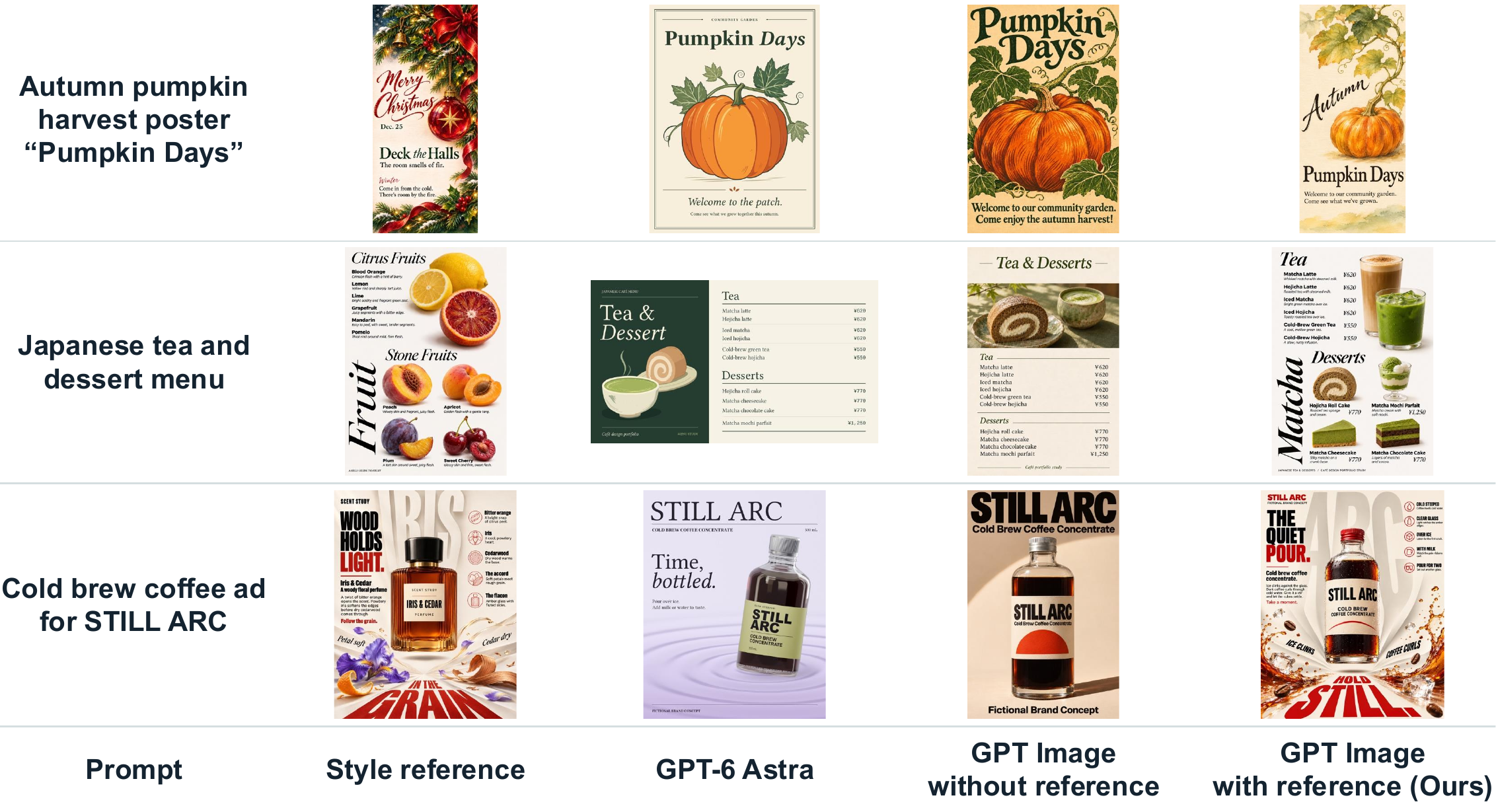}
    \caption{Visual comparison of designs produced by GPT6-Astra, GPT-Image, and DesignX.}
    \label{fig:visual-agent}
\end{figure*}

In Fig.~\ref{fig:visual-agent}, we compare the visual designs produced by three approaches. GPT6-Astra builds the design programmatically using tools such as PowerPoint and Blender. GPT-Image generates a design directly from the text prompt without a reference image. Our visual design agent, DesignX, selects the most suitable style reference image and uses it to guide GPT-Image alongside the text prompt. The reference-guided result is more visually cohesive and polished than the outputs of both baselines. We further decompose the DesignX output into layers and assemble them in PowerPoint, allowing users to edit individual elements while preserving the overall composition and style.

The figure shows a shortened version of the prompt. In the \href{https://zj-binxia.github.io/designx-project-page/\#results}{Visual comparisons} section of our project page, readers can compare the outputs side by side and download editable PowerPoint files for selected examples.


\section{Decomposition Cases}
\label{sec:Decomposition Cases}
Readers can inspect individual layers in selected PowerPoint examples available for download from the \href{https://zj-binxia.github.io/designx-project-page/\#decomposition}{Design decomposition} section of our project page. Qwen-Image-Layered~\cite{qwen-image-layer} extracts only a dozen or so layers per image, often merges distinct elements, and fails to isolate text and basic vector shapes. The commercial tool MagicLayer misses or merges many layers and does not support editing properties such as color and stroke width for some simple shapes and lines.
GPT-6 Astra frequently merges raster layers and leaves pixel artifacts around segmented objects. These observations are consistent with Tab.~\ref{tab:decomposition}, which shows that Astra produces few valid image layers. Astra also struggles to match fonts closely because it lacks an extensive external font library.
Our DesignX achieves the most accurate decomposition of raster elements, simple vector shapes, and lines, supporting everyday professional design workflows.

\section{Comparison with SVG Generation Methods}
\label{sec:svg}
Existing SVG generators such as StarVector~\cite{starvector}, OmniSVG~\cite{omnisvg}, and InternSVG~\cite{internsvg} primarily reproduce shape contours. They offer limited support for the capabilities central to DesignX: separating a design into vector layers, accurately reconstructing text, and generating independently editable SVG elements for shapes and strokes.

\begin{figure*}[!p]
    \centering
    \includegraphics[width=\textwidth]{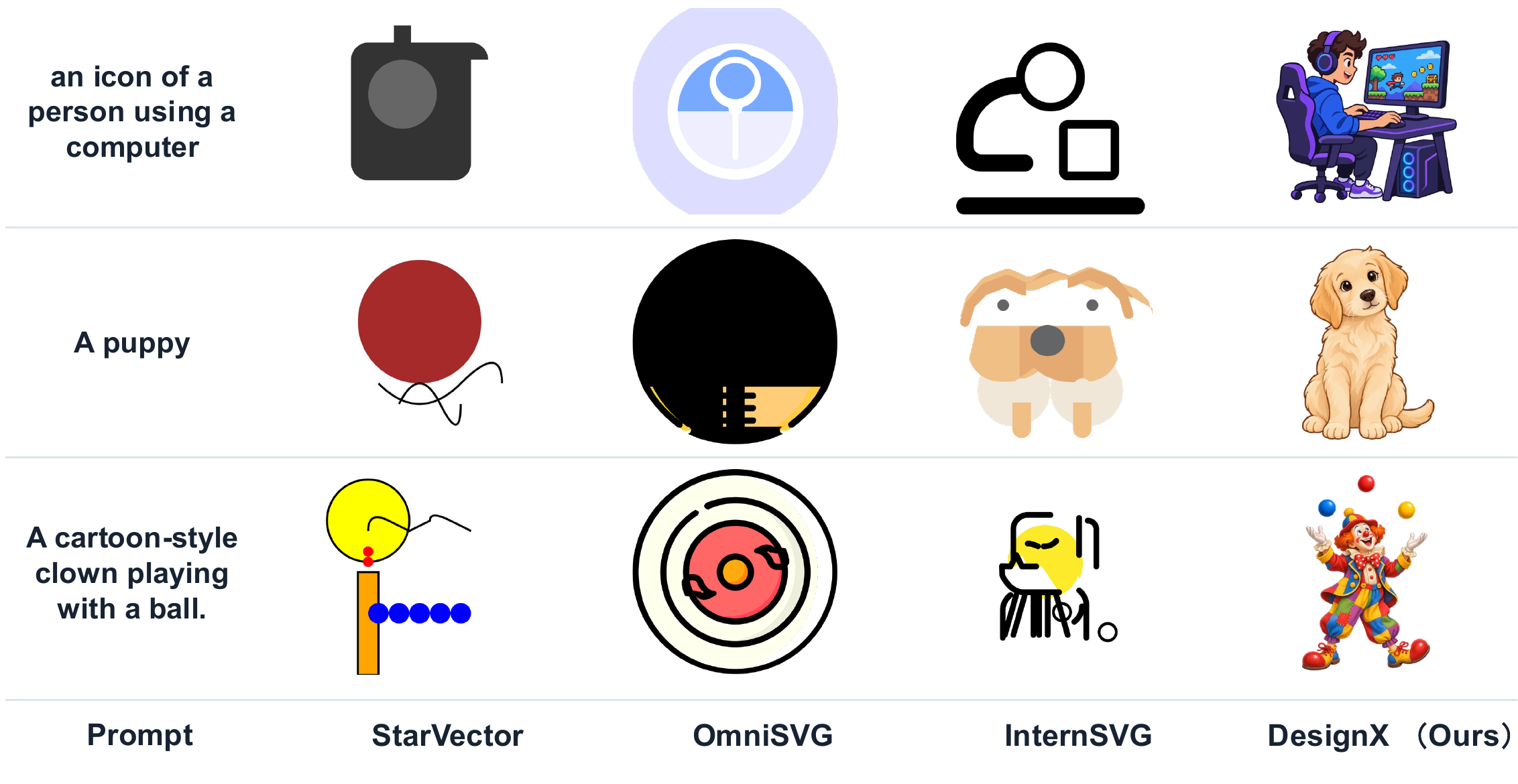}
    \caption{The visual comparison with SVG methods on complex vector graphics.}
    \label{fig:SVG}
\end{figure*}

Furthermore, as shown in Fig.~\ref{fig:SVG}, existing methods struggle to generate complex graphics. DesignX uses an RGBA-based diffusion transformer (DiT) to predict raster layers and then vectorizes them with VTracer. Compared with InternSVG, which uses a large language model to predict individual SVG paths, DesignX generates more visually appealing SVGs with greater efficiency. The \href{https://zj-binxia.github.io/designx-project-page/\#svg}{SVG comparisons} section of our project page provides side-by-side comparisons and downloadable SVG files.

\onecolumn
\begin{multicols}{2}
    \small
    \bibliographystyle{ieeenat_fullname}
    \bibliography{main}
\end{multicols}


\end{document}